\documentclass[10pt,twocolumn,letterpaper]{article}

\usepackage[pagenumbers]{cvpr} 

\usepackage{colortbl}
\definecolor{trackbest}{RGB}{191,221,247}
\definecolor{tracksecond}{RGB}{230,242,252}

\usepackage{pifont}

\usepackage{placeins}

\newcommand{\fulltrackdashline}[1]{%
  \multispan{#1}%
  \leaders\hbox{\rule{1.5pt}{\arrayrulewidth}\kern2pt}\hfill\cr
  \noalign{\vskip-\arrayrulewidth}%
}
\newcommand{\trackdashline}[1]{%
  \omit & \multispan{#1}%
  \leaders\hbox{\rule{1.5pt}{\arrayrulewidth}\kern2pt}\hfill\cr
  \noalign{\vskip-\arrayrulewidth}%
}

\newcommand{\ready}[1]{{\color{black}#1}}

\definecolor{cvprblue}{rgb}{0.21,0.49,0.74}
\usepackage[pagebackref,breaklinks,colorlinks,allcolors=cvprblue]{hyperref}

\def\confName{CVPR}
\def\confYear{2027}

\title{
You Only Denoise Once:\\$L_1$ Fine-Tuning for One-Step Action Prediction in World Action Models
}

\author{
\normalsize
Haodong Li$^\ast$\quad
Shaoteng Liu$^\dagger$\quad
Wei Huang\quad
Tianyu Wang\quad
Chongjian Ge\quad
Shuai Yang\quad
Chenzhi Liu\quad
Zanyi Wang\quad
\\\normalsize
Xi Chen\quad
Xiaojuan Qi\quad
Yukang Chen\quad
Zhe Lin\quad
Manmohan Chandraker\\\normalsize
UCSD\quad
Adobe
}

\begin{document}
\twocolumn[{%
  \maketitle
  \begin{minipage}{\textwidth}
  \captionsetup{type=figure,textfont=normalfont,skip=3pt}
  \centering
  \includegraphics[width=\linewidth]{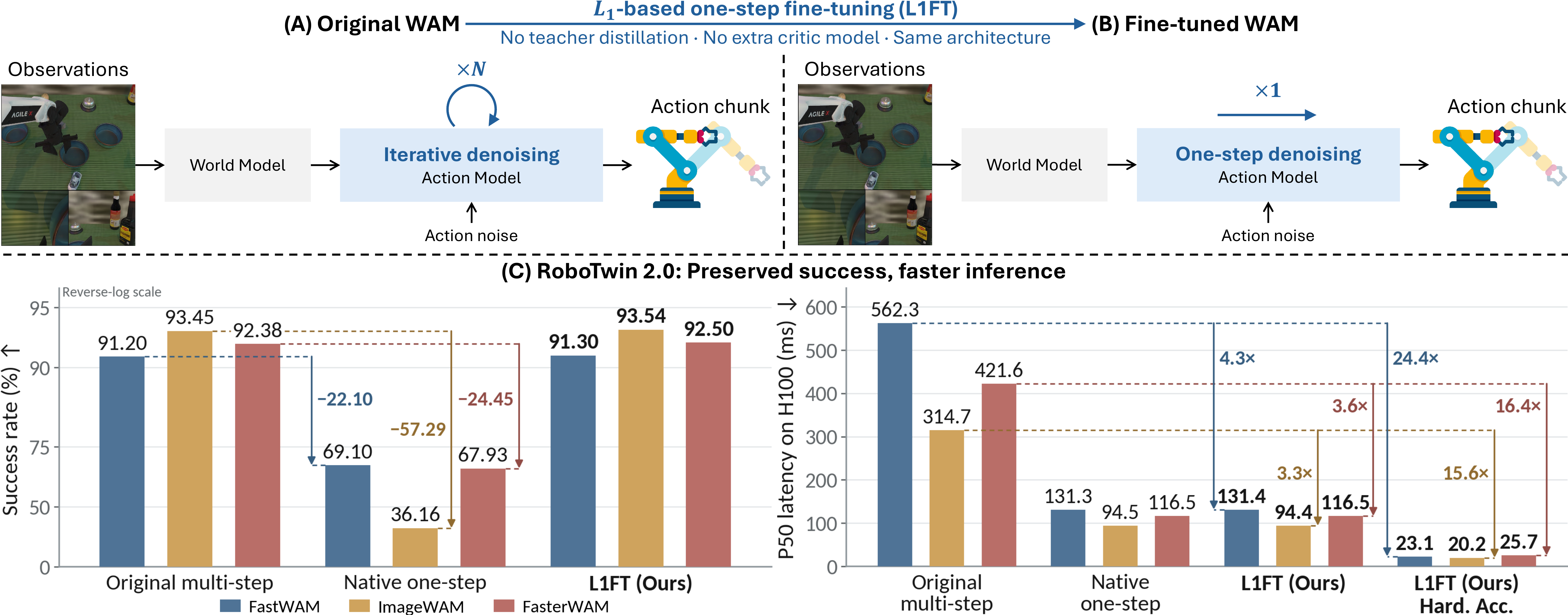}
  \caption{
  \ready{
    \textbf{L1FT ($L_1$-based one-step fine-tuning) turns iterative action denoising into one step while preserving task success.}
    \textbf{(A)}
    Iterative action denoising remains a major bottleneck to the efficient inference of WAMs, while native one-step denoising (without fine-tuning) can substantially degrade task success.
    \textbf{(B)}
    L1FT fine-tunes pretrained WAMs on demonstrated actions with an $L_1$ action loss, enabling one-step denoising with preserved performance.
    \textbf{(C)}
    On RoboTwin~2.0~\cite{chen2025robotwin2}, L1FT restores the original multi-step success rates of FastWAM~\cite{yuan2026fastwam}, ImageWAM~\cite{zhang2026imagewam}, and FasterWAM~\cite{zhao2026fasterwam} at substantially lower latency, with further speedups from hardware acceleration.
  }
}
  \label{fig:teaser}
\end{minipage}
\par
  \vspace{.75cm}
}]
\ready{

\begin{abstract}
Recent advances in world action models (WAMs) have reduced the time spent on future imagination at inference.
Yet many of these methods still retain iterative action denoising, which is becoming a major bottleneck of WAMs' inference efficiency.
Simply reducing action denoising to one step can substantially degrade task success.
We introduce \textbf{L1FT}\footnote{
Can be pronounced as ``lift''.
} ($L_1$-based one-step fine-tuning), a simple fine-tuning recipe that turns pretrained WAMs from iterative action denoising to one-pass prediction.
L1FT directly supervises one-step denoised actions with only an $L_1$ loss against demonstrated action chunks.
It retains the architecture, task conditioning, and non-action training objectives, without relying on teacher distillation or additional critic models.
We evaluate L1FT on FastWAM, ImageWAM, and FasterWAM, where multi-step action denoising dominates the inference time.
On LIBERO and RoboTwin~2.0, L1FT matches or exceeds all three models' original multi-step success rates with one-pass action prediction.
On RoboTwin~2.0, it improves success over native one-step denoising by 22.2, 57.4, and 24.6 percentage points, respectively, and achieves 3.3$\sim$4.3$\times$ speedups over the original multi-step policies.
With hardware acceleration, the speedup further becomes 15.6$\sim$24.4$\times$ (I/O excluded).
Real-world dynamic grasping results with FastWAM also support L1FT's ability to replace iterative action denoising with one-pass prediction while preserving task success.
Project page: \texttt{\url{https://haodong2000.github.io/L1FT}}.
\begingroup
\renewcommand{\thefootnote}{\ensuremath{\dagger}}
\footnotetext{Project lead.}
\renewcommand{\thefootnote}{\ensuremath{\ast}}
\footnotetext{Work done during HL's internship at Adobe.}
\endgroup
\end{abstract}

\section{Introduction}
\label{sec:intro}

Robots need low-latency action predictions to respond promptly to changes in their environments.
World action models use visual world modeling to guide the prediction of the next action chunk from current observations, but predicting future visuals and actions can be costly.
Recent advances in WAMs~\cite{ma2026fasterwam,fang2026bridgewam,akbari2026qwam,yuan2026fastwam,zhang2026imagewam,zhao2026fasterwam} have reduced the time spent on future imagination at inference.
FastWAM~\cite{yuan2026fastwam} omits future prediction at inference but retains it during training.
ImageWAM~\cite{zhang2026imagewam} replaces dense video generation with image editing.
FasterWAM~\cite{zhao2026fasterwam} computes future features once and reuses them during action denoising.
However, these models still generate each action chunk through iterative denoising.
As visual imagination becomes cheaper at inference, iterative action denoising becomes an increasingly significant source of inference latency.

We humans usually reason over a long horizon (e.g., planning fuel stops before a long drive).
Unfamiliar situations (e.g., unexpectedly seeing gas priced over \$7.00/gallon) can also require explicit reasoning.
Once underway, however, we largely rely on practiced skills for routine steering and adjusting speed on familiar roads, without explicitly reasoning before each movement.
Similarly, why not have WAMs predict a short action chunk on trained tasks in a single pass instead of using iterative denoising?

Simply reducing action denoising to one step saves computation but can substantially degrade task success.
On RoboTwin~2.0~\cite{chen2025robotwin2}, native one-step inference reduces FastWAM's average success rate from 91.20\% to 69.10\%, ImageWAM's from 93.45\% to 36.16\%, and FasterWAM's from 92.38\% to 67.93\% (Fig.~\ref{fig:teaser} and Tab.~\ref{tab:robotwin}).
The challenge is to retain the original multi-step policy's task performance with one-step action denoising.

Established step-reduction methods for image and video generation learn faster samplers using teacher-generated targets or distributional guidance~\cite{salimans2022progressive,yin2024dmd,yin2024dmd2}.
These distillation approaches have also been adapted to WAMs to reduce action or visual denoising steps~\cite{akbari2026flashwam,su2026onestepwam,luan2026snapflow,wang2024onedp,prasad2024consistencypolicy}.
Action chunks have far fewer dimensions than images or videos.
This difference motivates us to reconsider whether the distillation procedures developed for visual generation are necessary for action step reduction.
We therefore start with a simple adaptation: directly supervising the pretrained WAM's native one-step denoised actions with $L_1$ regression.
We show that simple supervised fine-tuning suffices to recover the original multi-step task performance.

We introduce $L_1$-based one-step fine-tuning (\textbf{L1FT}), a simple recipe that adapts pretrained WAMs from iterative action denoising to one-pass action prediction while preserving task success.
L1FT directly supervises action chunks produced by the native one-step sampler with an $L_1$ action loss against demonstrated actions.
It retains the architecture, task conditioning, and non-action training objectives, requiring no teacher distillation or additional critic models (Tab.~\ref{tab:conceptual}).
Demonstrated actions can vary for similar observations and task conditions.
Motivated by prior works on action prediction~\cite{zhao2023learning,kim2025openvlaoft}, we use $L_1$ supervision, whose linear penalty limits the relative influence of large prediction errors compared with squared $L_2$.

\begin{table}[t]
  \captionsetup{textfont=normalfont}
  \caption{
  \ready{
    \textbf{Conceptual comparison} of methods for reducing WAMs' action denoising steps through post-training.
    No teacher distillation means no model-generated targets or guidance, online or offline (including self-distillation).
    No extra models means no auxiliary guidance from additional score/critic models.
    No architecture change means no added modules or conditioning inputs.
    The first three methods were developed for visual generation.
  }
  }
  \label{tab:conceptual}
  \vspace{-.2cm}
  \centering
  \footnotesize
  \setlength{\tabcolsep}{2pt}
  \renewcommand{\arraystretch}{1.10}
  \newcommand{\conceptcell}[2]{%
    \begin{tabular}[c]{@{}#1@{}}#2\end{tabular}%
  }
  \newcommand{\conceptyes}{\ding{51}}
  \newcommand{\conceptno}{\ding{55}}
  \begin{tabular*}{\columnwidth}{@{\extracolsep{\fill}}lccc@{}}
    \toprule
    Method 
      & \conceptcell{c}{No teacher\\distillation}
      & \conceptcell{c}{No extra\\score/critic models}
      & \conceptcell{c}{No architecture\\change} \\
    \midrule
    \conceptcell{l}{Progressive\\Distillation~\cite{salimans2022progressive}}
      & \conceptno & \conceptyes & \conceptyes \\
    DMD~\cite{yin2024dmd}
      & \conceptno & \conceptno & \conceptyes \\
    DMD2~\cite{yin2024dmd2}
      & \conceptno & \conceptno & \conceptyes \\
    \midrule
    \conceptcell{l}{Consistency\\Policy~\cite{prasad2024consistencypolicy}}
      & \conceptno & \conceptyes & \conceptno \\
    OneDP-S~\cite{wang2024onedp}
      & \conceptno & \conceptno & \conceptyes \\
    OneDP-D~\cite{wang2024onedp}
      & \conceptno & \conceptyes & \conceptyes \\
    SnapFlow~\cite{luan2026snapflow}
      & \conceptno & \conceptyes & \conceptno \\
    Flash-WAM~\cite{akbari2026flashwam}
      & \conceptno & \conceptyes & \conceptyes \\
    1Step-WAM~\cite{su2026onestepwam}
      & \conceptno & \conceptyes & \conceptno \\
    \midrule
    \textbf{L1FT (Ours)}
      & \conceptyes & \conceptyes & \conceptyes \\
    \bottomrule
  \end{tabular*}
  \vspace{-.15cm}
\end{table}

\begin{figure*}[t]
    \centering
    \captionsetup{textfont=normalfont}
    \includegraphics[width=\linewidth]{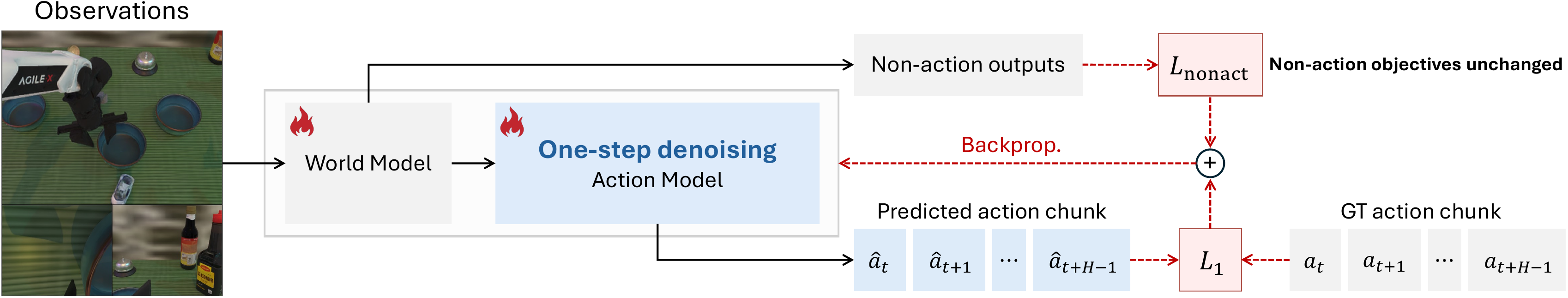}
\vspace{-.6cm}
    \caption{
        \ready{
            \textbf{Overview of L1FT.}
            L1FT fine-tunes a pretrained WAM to predict the next action chunk of length $H$ with one-step action denoising.
            An $L_1$ loss supervises the native one-step denoised actions against demonstrated actions.
            L1FT retains the architecture, task conditioning, and non-action objectives $L_{\mathrm{nonact}}$.
            It requires no teacher distillation or additional critic models.
            Both world and action models are trainable during fine-tuning.
            Action noise and task conditions are omitted for clarity.
        }
    }
    \label{fig:pipeline}
\vspace{-.3cm}
\end{figure*}

We evaluate L1FT on FastWAM~\cite{yuan2026fastwam}, ImageWAM~\cite{zhang2026imagewam}, and FasterWAM~\cite{zhao2026fasterwam}, where multi-step action denoising dominates the inference time, taking up 84\%, 71\%, and 78\%, respectively.
Our main quantitative comparison uses LIBERO~\cite{liu2023libero} and RoboTwin~2.0~\cite{chen2025robotwin2}.
As shown in Tabs.~\ref{tab:libero} and~\ref{tab:robotwin}, L1FT matches or exceeds the original multi-step success rates of all three pretrained WAMs.
It also achieves higher success rates than the compared distillation-based step-reduction methods for general visual generation~\cite{yin2024dmd2} and WAMs~\cite{akbari2026flashwam,su2026onestepwam,luan2026snapflow}.
On RoboTwin~2.0, it improves success over native one-step inference by 22.2, 57.4, and 24.6 percentage points for FastWAM, ImageWAM, and FasterWAM, respectively.
Across both benchmarks, reducing action denoising from multiple steps to one yields $3.1\times$ to $4.3\times$ inference speedups, with further gains from hardware acceleration.
Real-world dynamic grasping results with FastWAM also support L1FT's effectiveness in replacing iterative action denoising with one-pass prediction while preserving task success.
Our summarized contributions are:

\begin{itemize}
    \item We introduce \textbf{L1FT}, a simple fine-tuning recipe that directly supervises a pretrained WAM's native one-step action sampler with an $L_1$ loss.
    It requires no teacher distillation, auxiliary critic models, or architectural changes.
    \item Experiments on three pretrained WAMs across LIBERO and RoboTwin~2.0 show that L1FT preserves task success with substantially reduced inference latency.
    Real-world dynamic grasping with FastWAM further supports its effectiveness.
\end{itemize}

\section{Related Works}
\label{sec:related_works}

\subsection{World action models}

World action models use visual world modeling to guide action prediction.
Unified World Models~\cite{zhu2025uwm} and Motus~\cite{bi2025motus} jointly model future videos and actions through iterative denoising.
Recent advances in WAMs~\cite{ma2026fasterwam,fang2026bridgewam,akbari2026qwam,yuan2026fastwam,zhang2026imagewam,chen2026lawam,zhao2026fasterwam} have reduced the time spent on future imagination at inference.
FastWAM~\cite{yuan2026fastwam} omits future prediction at inference but retains it during training.
ImageWAM~\cite{zhang2026imagewam} replaces dense video generation with image editing.
LaWAM~\cite{chen2026lawam} conditions actions on compact future latents.
FasterWAM~\cite{zhao2026fasterwam} computes future features once and reuses them during action denoising.
Yet these WAMs still generate each action chunk through iterative action denoising, which is becoming a significant source of inference latency.

\subsection{Step reduction in visual generation}
\label{sec:distill_visgen}

Distillation methods reduce the number of sampling steps in visual generation using model-generated targets or distributional guidance.
Progressive Distillation~\cite{salimans2022progressive} repeatedly replaces two teacher sampling steps with one student step.
DMD~\cite{yin2024dmd} and DMD2~\cite{yin2024dmd2} use teacher scores and an auxiliary model to provide distributional guidance.
DMD2 removes the regression loss on teacher-generated targets and adds adversarial supervision from real images.

\subsection{Step reduction in WAMs}

Recent step reduction methods for WAMs largely follow the distillation approaches discussed in Sec.~\ref{sec:distill_visgen}.
Consistency Policy~\cite{prasad2024consistencypolicy} learns consistency along the pretrained multi-step model's denoising trajectories.
OneDP~\cite{wang2024onedp} trains a one-step student to match the teacher's action distribution.
SnapFlow~\cite{luan2026snapflow} uses self-distillation with added destination-time conditioning.
Flash-WAM~\cite{akbari2026flashwam} applies consistency distillation to both visual and action modalities.
1Step-WAM~\cite{su2026onestepwam} freezes the pretrained model and uses its multi-step actions to train a velocity calibrator.
L1FT instead directly supervises the pretrained WAM's native one-step action output with an $L_1$ loss against demonstrated actions.
It retains the architecture and requires no teacher distillation or additional critic models (Tab.~\ref{tab:conceptual}).

OFT~\cite{kim2025openvlaoft} is also closely related but studies vision-language-action models (VLAs) in a different setting: fine-tuning a pretrained generalist VLA on datasets of new tasks.
It replaces autoregressive discrete token prediction in OpenVLA~\cite{kim2024openvla} with parallel decoding and a continuous action head.
L1FT instead adapts WAMs already pretrained on the target tasks to one-step action prediction while preserving their original multi-step task performance.
The training data, testing data, and evaluation protocol remain unchanged.

\section{Method}
\label{sec:method}

\begin{figure*}[t]
    \centering
    \captionsetup{textfont=normalfont,skip=4pt}
    \includegraphics[width=\linewidth]{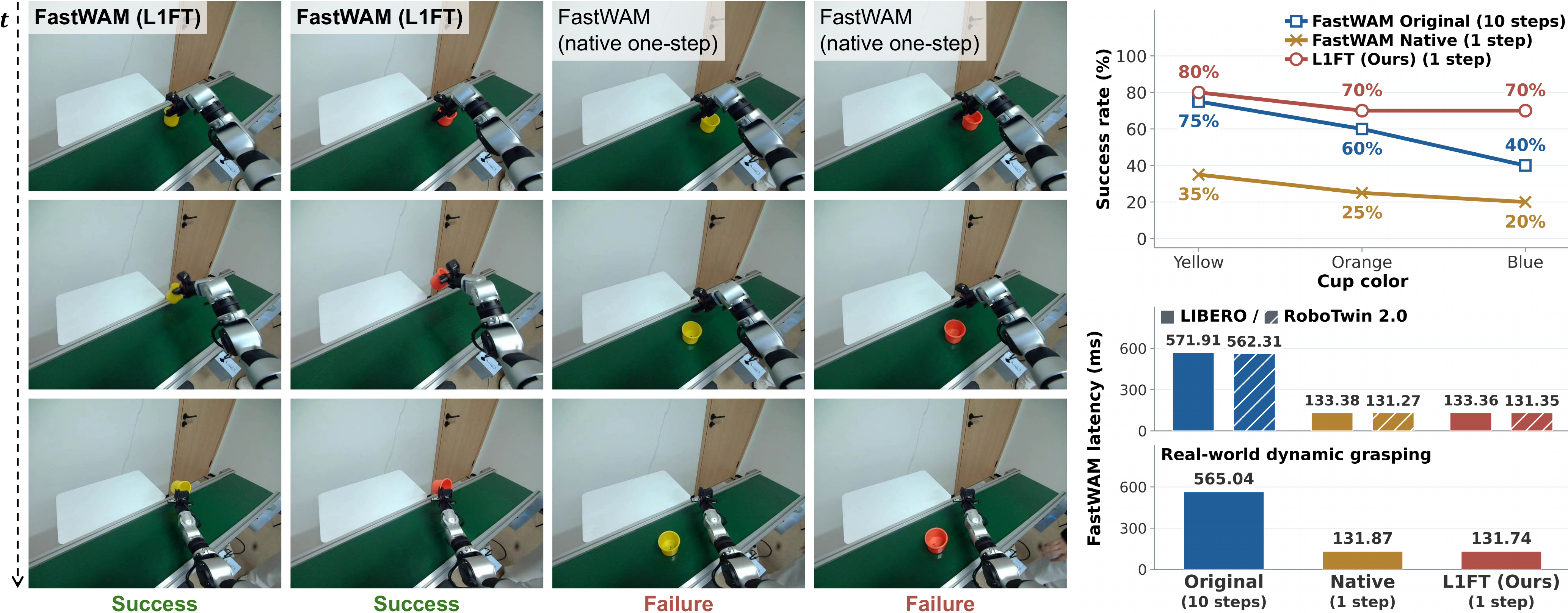}
    \caption{
        \textbf{Real-world dynamic grasping with FastWAM~\cite{yuan2026fastwam}.}
        \textbf{Left:} L1FT lifts the moving cup, while native one-step inference fails.
        Frames at 4.0, 6.0, and 8.0\,s are shown from top to bottom.
        \textbf{Right:} real-world success rates by cup color and the inference latency on LIBERO~\cite{liu2023libero}, RoboTwin~2.0~\cite{chen2025robotwin2}, and the real-world task.
        As the cup continues moving during inference,
        L1FT's lower latency reduces the cup's displacement before execution, helping explain its higher success rate than that of the original ten-step policy.
        \textbf{Raw video recordings are provided in our supplementary material.}
    }
    \label{fig:qc_real}
\vspace{-.3cm}
\end{figure*}

As illustrated in Fig.~\ref{fig:pipeline}, L1FT fine-tunes a pretrained WAM to predict the next action chunk with one-step action denoising.
L1FT reuses the demonstrated actions from the pretraining stage to directly supervise the action chunks produced by its native one-step sampler.
We describe the L1FT pipeline in Sec.~\ref{sec:one_pass_prediction}, the training losses in Sec.~\ref{sec:training_objectives}, and hardware acceleration in Sec.~\ref{sec:hardware_acceleration}.

\subsection{L1FT: $L_1$-based one-step fine-tuning}
\label{sec:one_pass_prediction}

Let ${\boldsymbol c}_t$ denote the current observations and task instruction at the current step.
The policy model predicts an action chunk $\widehat A=(\hat{\boldsymbol a}_t,\ldots,\hat{\boldsymbol a}_{t+H-1})\in\mathbb R^{H\times d_a}$ from ${\boldsymbol c}_t$, where $H$ is the prediction horizon and $d_a$ is the action dimension.
We focus on pretrained WAMs that predict action chunks through iterative denoising from Gaussian action noise ${\boldsymbol z}_a$.
Instead of distilling a student model using distributional guidance or consistency regularization, L1FT directly fine-tunes the native one-step action sampler, initializing the model parameters $\theta$ from the pretrained weights:
\begin{equation}
    \widehat A=\pi_\theta^{(1)}({\boldsymbol z}_a,{\boldsymbol c}_t),
    \quad {\boldsymbol z}_a\in\mathbb R^{H\times d_a}.
    \label{eq:one_pass_prediction}
\end{equation}
Here $\pi_\theta^{(1)}$ shares the same architecture and task conditioning with the pretrained WAM.
The superscript $(1)$ denotes one-step action prediction.

During fine-tuning, L1FT directly supervises the output of Eq.~\eqref{eq:one_pass_prediction} with demonstrated actions.
At deployment, the same one-step WAM $\pi_\theta^{(1)}$ predicts the next action chunk from the current observation, followed by robot execution.

\subsection{Training losses}
\label{sec:training_objectives}

Let $A=({\boldsymbol a}_t,\ldots,{\boldsymbol a}_{t+H-1})$ be the demonstrated action chunk.
We replace the original action-denoising objective with the mean $L_1$ error on the one-step denoised actions:
\begin{equation}
    L_{\mathrm{act}}(\theta)
    =\frac{1}{d_a}\frac{1}{H}\sum_{h=0}^{H-1}
    \lVert\hat{\boldsymbol a}_{t+h}-{\boldsymbol a}_{t+h}\rVert_1.
    \label{eq:action_l1}
\end{equation}
We average this loss over the minibatch.

Different action sequences can complete the same task from the same observation~\cite{chi2023diffusionpolicy}.
Under squared $L_2$, the gradient magnitude with respect to each predicted action coordinate grows with its absolute error.
Under $L_1$, it is constant for nonzero errors.
We therefore use $L_1$ to reduce the relative influence of large action discrepancies when fitting the demonstrated action chunks~\cite{kim2025openvlaoft,zhao2023learning}.
Sec.~\ref{sec:exp_ablation} evaluates this choice against squared $L_2$ supervision.

We jointly fine-tune the world and action models with
\begin{equation}
    \mathcal{L}_{\mathrm{L1FT}}(\theta)
    =\lambda_{\text{act}} L_{\mathrm{act}}(\theta)
    +L_{\mathrm{nonact}}(\theta).
    \label{eq:l1ft_objective}
\end{equation}
Here, $L_{\mathrm{nonact}}$ is the original weighted sum of non-action losses, also averaged over the minibatch.
We retain these losses and their weights, together with the weight $\lambda_{\text{act}}$ of the action loss.
Among the training losses, only the action objective changes.
During fine-tuning, L1FT requires no teacher distillation or auxiliary critic models.

Specifically, for FastWAM~\cite{yuan2026fastwam} and FasterWAM~\cite{zhao2026fasterwam}, we retain video flow-matching supervision.
For ImageWAM~\cite{zhang2026imagewam}, we retain image flow-matching supervision.
The inherited text encoders and VAEs remain frozen.

\subsection{Hardware acceleration}
\label{sec:hardware_acceleration}

After reducing action denoising to one step, we further lower inference latency with CUDA Graphs and selective compilation.
CUDA Graphs capture visual encoding and action prediction at fixed input shapes.
Each inference copies current inputs into fixed buffers and replays the graph, reducing CPU dispatch and kernel-launch overhead.
Selective compilation fuses smaller elementwise operations into fewer GPU kernels, reducing kernel launches and intermediate memory traffic.
We keep the model's original numerical precision before and after hardware acceleration.
Given the same inputs, the accelerated model also produces full action chunks that are bitwise identical to those produced before acceleration.

}
\section{Experiments}
\label{sec:experiments}

\ready{
\subsection{Experimental setup}
\label{sec:exp_setup}

\noindent\textbf{Simulated benchmarks.}
Our main quantitative evaluation uses LIBERO~\cite{liu2023libero} and RoboTwin~2.0~\cite{chen2025robotwin2}.
On LIBERO, we evaluate all 40 single-arm tasks in the Spatial, Object, Goal, and Long suites, using 50 fixed initial states per task (2,000 episodes).
On RoboTwin~2.0, we evaluate all 50 bimanual tasks under Clean and Random conditions, using 100 fixed cases per task per condition (10,000 episodes).

\noindent\textbf{Pretrained WAMs.}
We evaluate L1FT and other step-reduction baselines on the pretrained checkpoints of FastWAM~\cite{yuan2026fastwam}, ImageWAM~\cite{zhang2026imagewam}, and FasterWAM~\cite{zhao2026fasterwam}, where multi-step action denoising dominates inference time.
Specifically, iterative action denoising accounts for approximately $84\%$, $71\%$, and $78\%$ of inference time, respectively.

\noindent\textbf{Training protocol (simulated benchmarks).}
We fine-tune these WAMs from their released checkpoints pretrained on the corresponding benchmarks.
The training sets contain 1,693 demonstrations for LIBERO and 27,500 for RoboTwin~2.0.
We jointly optimize both the world and action models of each pretrained WAM with Eq.~\eqref{eq:l1ft_objective} using AdamW~\cite{loshchilov2017decoupled} with BF16 precision.
The learning rate is $10^{-5}$.
The global batch size is 128 on LIBERO and 1,024 on RoboTwin~2.0.
The action-loss weight $\lambda_\text{act}$ is 1.0.
We retain the video flow-matching loss with weight 1.0 for FastWAM and FasterWAM, and the image flow-matching loss with weight 0.5 for ImageWAM.
The default training budget is 1.0 epoch.
Estimated training time is 7$\sim$8 hours on 8 A100-SXM4-80GB GPUs for LIBERO and 10$\sim$12 hours on 8$\times$8 A100-SXM4-80GB GPUs for RoboTwin~2.0.

\noindent\textbf{Evaluation protocol (simulated benchmarks).}
We report success rate (SR, \%) as the percentage of successful episodes.
Average SR is the mean over four LIBERO suites or two RoboTwin~2.0 conditions.
We evaluate all L1FT variants and baselines ourselves on A100-SXM4-80GB GPUs, using the same initial states and success criteria.
On LIBERO, we allow 400 control steps for Spatial/Object/Goal and 700 for Long, excluding 30 initial settling steps.
On RoboTwin~2.0, we use the official task-specific limits of 400$\sim$1,700 control steps.
RGB observations comprise external and wrist views on LIBERO, and a head view and two wrist views on RoboTwin~2.0.
Under this shared evaluation protocol, we retain each pretrained WAM's official inference settings.
FastWAM~\cite{yuan2026fastwam} executes 10 actions between replans on LIBERO and 24 on RoboTwin~2.0.
ImageWAM~\cite{zhang2026imagewam} executes 12 and 16.
FasterWAM~\cite{zhao2026fasterwam} executes 10 and 28.

In the main comparisons (Tabs.~\ref{tab:robotwin},~\ref{tab:libero}), we also measure native eager end-to-end (E2E) latency per action chunk on one H100-80GB-HBM3 GPU at batch size~1.
We report the median (P50) CUDA-synchronized wall-clock time from CPU observations to CPU actions, including I/O processing and task conditioning.
All methods retain their native precision, without the hardware optimizations described in Sec.~\ref{sec:exp_efficiency}.

\noindent\textbf{Baselines (simulated benchmarks).}
For each pretrained WAM, we compare L1FT with the original multi-step policy and native one-step inference, as well as recent step-reduction methods in both WAMs and visual generation: DMD2~\cite{yin2024dmd2}, SnapFlow~\cite{luan2026snapflow}, Flash-WAM~\cite{akbari2026flashwam}, and 1Step-WAM~\cite{su2026onestepwam}.
For all step-reduction baselines, we follow their official fine-tuning protocols.
For a more comprehensive comparison, we also include broader VLA~\cite{black2024pi0,physicalintelligence2025pi05,zheng2025xvla,wu2026lingbotvla,nvidia2025groot,kim2025openvlaoft} and WAM~\cite{bi2025motus,li2026lingbotva,chen2026lawam,fang2026lewam,wang2026nowwam,kim2026cosmospolicy} baselines in Tabs.~\ref{tab:robotwin} and~\ref{tab:libero} using their official inference settings.

\begin{figure}[t]
    \centering
    \captionsetup{textfont=normalfont,skip=4pt}
    \includegraphics[width=\linewidth]{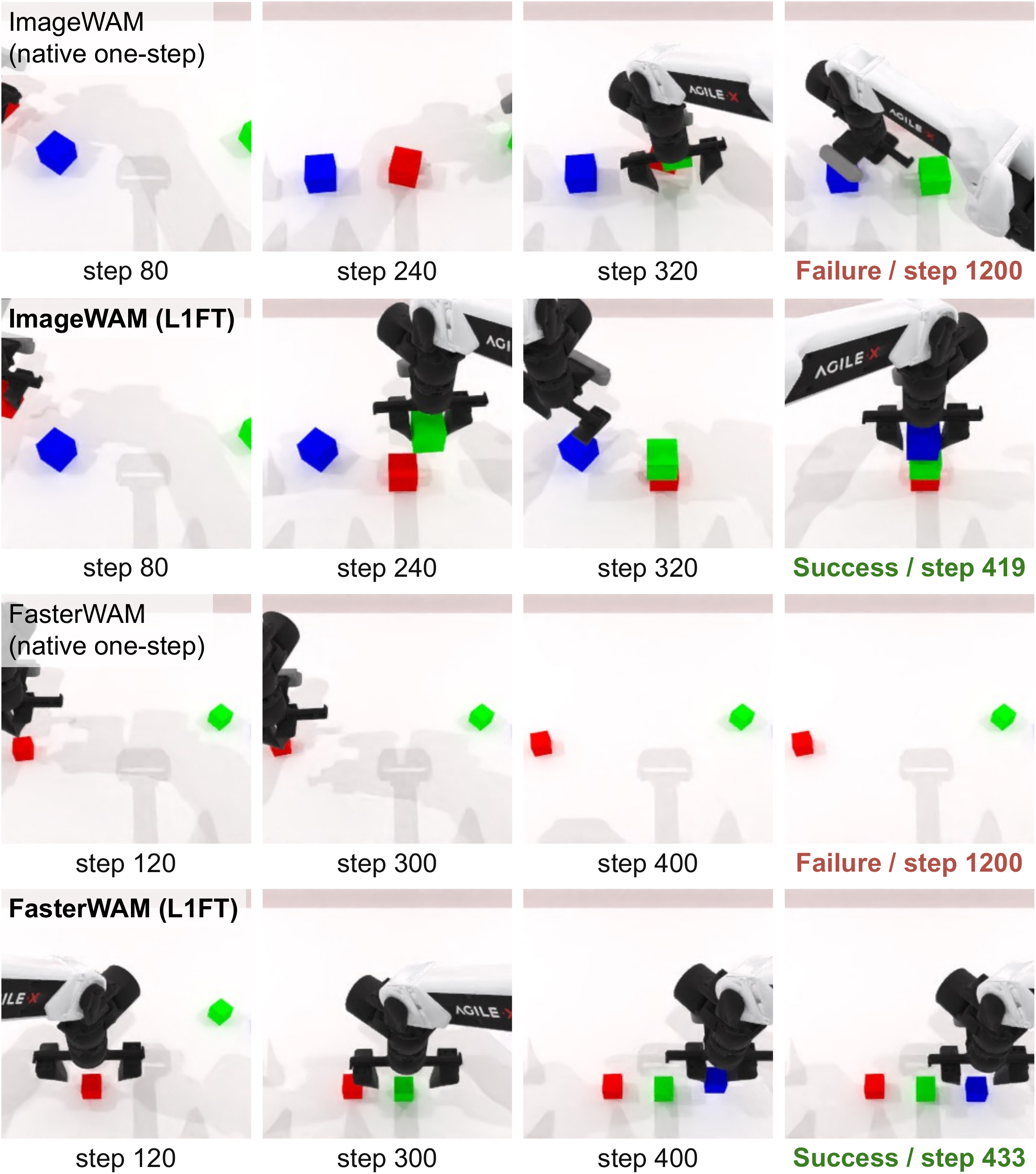}
    \caption{
    \ready{
        \textbf{Qualitative comparison on RoboTwin~2.0~\cite{chen2025robotwin2}.}
        We compare ImageWAM~\cite{zhang2026imagewam} (top) and FasterWAM~\cite{zhao2026fasterwam} (bottom) before and after L1FT fine-tuning.
        Each pair uses the same initial scene and one-step action denoising per chunk.
        L1FT completes the block stacking task in 419 control steps and block ordering in 433.
        Both native one-step policies exhaust the 1200-step budget without success.
    }
    }
    \label{fig:qc_sim}
\vspace{-.3cm}
\end{figure}

\noindent\textbf{Implementation details.}
The active action dimension $d_a$ is 7 on LIBERO and 14 on RoboTwin~2.0.
For L1FT, we sample Gaussian action noise once per pretrained WAM and hold it fixed throughout fine-tuning and inference.
This action noise is shared across examples and is not optimized.
Sec.~\ref{sec:exp_ablation} compares fixed and fresh noise.

\begin{table*}[t]
    \centering
    \captionsetup{textfont=normalfont}
    \caption{
    \ready{
        \textbf{Main quantitative comparison on RoboTwin~2.0~\cite{chen2025robotwin2}.}
        L1FT matches or exceeds the original ten-step policies' average SRs with one-step action denoising per chunk.
        Native eager E2E speedups are $3.3\times$ to $4.3\times$ across the three pretrained WAMs.
        P50 native eager E2E latency is measured per chunk on one H100 at batch size~1, including I/O and task conditioning.
        Original and native one-step use the same pretrained weights and perform ten-step and one-step action denoising, respectively.
        Bold and underline mark the best and second-best values overall in each column.
        Darker and lighter blue mark the best and second-best values among fine-tuned variants within each pretrained WAM.
    }
    }
    \label{tab:robotwin}
    \vspace{-.2cm}
    \footnotesize
    \setlength{\tabcolsep}{4pt}
    \renewcommand{\arraystretch}{1.06}
    \begin{tabular*}{\textwidth}{@{\extracolsep{\fill}}llcccc}
        \toprule
        & & \multicolumn{3}{c}{Success rate (\%) $\uparrow$} & P50 latency \\
        \cmidrule(lr){3-5}
        Base model & Inference policy & Clean & Random & Average & (ms) $\downarrow$ \\
        \midrule
        $\pi_{0}$~\cite{black2024pi0} & Original & 65.92 & 58.40 & 62.16 & 247.30 \\
        X-VLA~\cite{zheng2025xvla} & Original & 72.80 & 72.84 & 72.82 & 143.97 \\
        $\pi_{0.5}$~\cite{physicalintelligence2025pi05} & Original & 82.74 & 76.76 & 79.75 & 279.30 \\
        LingBot-VLA~\cite{wu2026lingbotvla} & Original & 87.24 & 86.18 & 86.71 & 750.74 \\
        \midrule
        Motus~\cite{bi2025motus} & Original & 87.66 & 85.30 & 86.48 & 2869.14 \\
        LingBot-VA~\cite{li2026lingbotva} & Original & 90.58 & 90.72 & 90.65 & 4575.06 \\
        LaWAM~\cite{chen2026lawam} & Original & 92.88 & 89.22 & 91.05 & 228.57 \\
        LeWAM~\cite{fang2026lewam} & Original & 91.90 & 90.66 & 91.28 & 179.80 \\
        \fulltrackdashline{6}
        & Original & 91.76 & 90.64 & 91.20 & 562.31 \\
        & Native one-step & 70.12 & 68.08 & 69.10 & 131.27 \\
        \trackdashline{5}
        & DMD2~\cite{yin2024dmd2} & 82.48 & 83.40 & 82.94 & \cellcolor{trackbest}131.17 \\
        FastWAM~\cite{yuan2026fastwam} & SnapFlow~\cite{luan2026snapflow} & 90.52 & 86.96 & 88.74 & 139.99 \\
        & Flash-WAM~\cite{akbari2026flashwam} & 90.44 & 89.80 & 90.12 & \cellcolor{tracksecond}131.24 \\
        & 1Step-WAM~\cite{su2026onestepwam} & \cellcolor{tracksecond}91.10 & \cellcolor{trackbest}90.68 & \cellcolor{tracksecond}90.89 & 132.34 \\
        & \textbf{L1FT (Ours)} & \cellcolor{trackbest}92.24 & \cellcolor{tracksecond}90.36 & \cellcolor{trackbest}91.30 & 131.35 \\
        \fulltrackdashline{6}
        & Original & \underline{93.62} & \underline{93.28} & \underline{93.45} & 314.73 \\
        & Native one-step & 35.64 & 36.68 & 36.16 & \underline{94.53} \\
        \trackdashline{5}
        & DMD2~\cite{yin2024dmd2} & 64.52 & 65.40 & 64.96 & 94.59 \\
        ImageWAM~\cite{zhang2026imagewam} & SnapFlow~\cite{luan2026snapflow} & 88.00 & 88.24 & 88.12 & 97.96 \\
        & Flash-WAM~\cite{akbari2026flashwam} & 91.56 & 91.04 & 91.30 & \cellcolor{tracksecond}\underline{94.53} \\
        & 1Step-WAM~\cite{su2026onestepwam} & \cellcolor{tracksecond}92.26 & \cellcolor{tracksecond}92.62 & \cellcolor{tracksecond}92.44 & 95.92 \\
        & \textbf{L1FT (Ours)} & \cellcolor{trackbest}\textbf{93.64} & \cellcolor{trackbest}\textbf{93.44} & \cellcolor{trackbest}\textbf{93.54} & \cellcolor{trackbest}\textbf{94.36} \\
        \fulltrackdashline{6}
        & Original & 92.86 & 91.90 & 92.38 & 421.60 \\
        & Native one-step & 67.44 & 68.42 & 67.93 & 116.52 \\
        \trackdashline{5}
        & DMD2~\cite{yin2024dmd2} & 88.28 & 86.74 & 87.51 & \cellcolor{trackbest}116.43 \\
        FasterWAM~\cite{zhao2026fasterwam} & SnapFlow~\cite{luan2026snapflow} & 89.38 & 89.12 & 89.25 & 116.79 \\
        & Flash-WAM~\cite{akbari2026flashwam} & 92.10 & 91.46 & 91.78 & 116.55 \\
        & 1Step-WAM~\cite{su2026onestepwam} & \cellcolor{tracksecond}92.38 & \cellcolor{tracksecond}92.28 & \cellcolor{tracksecond}92.33 & 117.33 \\
        & \textbf{L1FT (Ours)} & \cellcolor{trackbest}92.64 & \cellcolor{trackbest}92.36 & \cellcolor{trackbest}92.50 & \cellcolor{tracksecond}116.52 \\
        \bottomrule
    \end{tabular*}
    \vspace{-.15cm}
\end{table*}

\begin{table*}[t]
    \centering
    \captionsetup{textfont=normalfont}
    \caption{
    \ready{
        \textbf{Main quantitative comparison on LIBERO~\cite{liu2023libero}.}
        L1FT outperforms the original ten-step policies and all compared step-reduction methods in average SR across the three pretrained WAMs.
        Timing and notation follow Tab.~\ref{tab:robotwin}.
    }
    }
    \label{tab:libero}
    \vspace{-.2cm}
    \footnotesize
    \setlength{\tabcolsep}{4pt}
    \renewcommand{\arraystretch}{1.08}
    \begin{tabular*}{\textwidth}{@{\extracolsep{\fill}}llcccccc}
        \toprule
        & & \multicolumn{5}{c}{Success rate (\%) $\uparrow$} & P50 latency \\
        \cmidrule(lr){3-7}
        Base model & Inference policy & Spatial & Object & Goal & Long & Average & (ms) $\downarrow$ \\
        \midrule
        $\pi_{0}$~\cite{black2024pi0} & Original & 96.80 & 99.20 & 91.60 & 83.00 & 92.65 & 240.34 \\
        GR00T N1.7~\cite{nvidia2025groot} & Original & 96.80 & 98.80 & 97.00 & 90.80 & 95.85 & 146.91 \\
        X-VLA~\cite{zheng2025xvla} & Original & 97.00 & 98.80 & 96.60 & 96.20 & 97.15 & 136.28 \\
        OpenVLA-OFT~\cite{kim2025openvlaoft} & Original & 97.80 & 98.60 & 98.40 & 95.00 & 97.45 & \textbf{90.01} \\
        $\pi_{0.5}$~\cite{physicalintelligence2025pi05} & Original & 98.20 & 99.00 & 98.20 & 96.20 & 97.90 & 278.63 \\
        \midrule
        LingBot-VA~\cite{li2026lingbotva} & Original & 93.80 & 99.20 & 93.80 & 97.20 & 96.00 & 4131.02 \\
        Motus~\cite{bi2025motus} & Original & 96.80 & \underline{99.80} & 96.60 & 97.60 & 97.70 & 2824.22 \\
        Cosmos Policy~\cite{kim2026cosmospolicy} & Original & 96.60 & \underline{99.80} & 98.00 & 98.00 & 98.10 & 532.42 \\
        NowWAM~\cite{wang2026nowwam} & Original & \underline{99.20} & \textbf{100.00} & \textbf{99.80} & 95.00 & 98.50 & \underline{90.35} \\
        LaWAM~\cite{chen2026lawam} & Original & 98.80 & 99.60 & 98.80 & 98.00 & \underline{98.80} & 232.69 \\
        \fulltrackdashline{8}
        & Original & 97.00 & 99.40 & 96.00 & 93.40 & 96.45 & 571.91 \\
        & Native one-step & 93.60 & 99.20 & 97.40 & 94.20 & 96.10 & 133.38 \\
        \trackdashline{7}
        & SnapFlow~\cite{luan2026snapflow} & 96.00 & 96.80 & 93.40 & 78.40 & 91.15 & 142.21 \\
        FastWAM~\cite{yuan2026fastwam} & Flash-WAM~\cite{akbari2026flashwam} & 97.20 & \cellcolor{trackbest}99.20 & 96.60 & \cellcolor{trackbest}95.00 & 97.00 & 133.40 \\
        & 1Step-WAM~\cite{su2026onestepwam} & \cellcolor{trackbest}98.00 & \cellcolor{tracksecond}99.00 & \cellcolor{tracksecond}98.00 & \cellcolor{tracksecond}93.40 & 97.10 & 134.23 \\
        & DMD2~\cite{yin2024dmd2} & \cellcolor{tracksecond}97.40 & \cellcolor{tracksecond}99.00 & 97.40 & \cellcolor{trackbest}95.00 & \cellcolor{tracksecond}97.20 & \cellcolor{trackbest}133.33 \\
        & \textbf{L1FT (Ours)} & 96.80 & \cellcolor{trackbest}99.20 & \cellcolor{trackbest}98.20 & \cellcolor{trackbest}95.00 & \cellcolor{trackbest}97.30 & \cellcolor{tracksecond}133.36 \\
        \fulltrackdashline{8}
        & Original & 96.20 & 99.60 & 98.00 & 96.20 & 97.50 & 311.68 \\
        & Native one-step & 95.00 & 99.40 & 97.60 & 92.80 & 96.20 & 99.56 \\
        \trackdashline{7}
        & SnapFlow~\cite{luan2026snapflow} & 96.00 & \cellcolor{trackbest}\textbf{100.00} & 95.40 & 92.40 & 95.95 & 103.92 \\
        ImageWAM~\cite{zhang2026imagewam} & DMD2~\cite{yin2024dmd2} & 95.00 & \cellcolor{tracksecond}\underline{99.80} & 95.80 & \cellcolor{trackbest}\underline{98.20} & 97.20 & 99.61 \\
        & Flash-WAM~\cite{akbari2026flashwam} & 96.20 & \cellcolor{trackbest}\textbf{100.00} & 97.40 & 97.40 & 97.75 & \cellcolor{tracksecond}99.59 \\
        & 1Step-WAM~\cite{su2026onestepwam} & \cellcolor{tracksecond}96.80 & \cellcolor{tracksecond}\underline{99.80} & \cellcolor{trackbest}98.40 & 96.80 & \cellcolor{tracksecond}97.95 & 100.19 \\
        & \textbf{L1FT (Ours)} & \cellcolor{trackbest}98.60 & 99.60 & \cellcolor{tracksecond}98.00 & \cellcolor{tracksecond}97.80 & \cellcolor{trackbest}98.50 & \cellcolor{trackbest}99.04 \\
        \fulltrackdashline{8}
        & Original & \textbf{99.60} & \underline{99.80} & 98.00 & 97.60 & 98.75 & 428.86 \\
        & Native one-step & \underline{99.20} & \textbf{100.00} & 98.20 & 97.00 & 98.60 & 116.68 \\
        \trackdashline{7}
        & SnapFlow~\cite{luan2026snapflow} & \cellcolor{tracksecond}98.60 & 98.40 & 95.40 & 92.00 & 96.10 & 117.08 \\
        & DMD2~\cite{yin2024dmd2} & \cellcolor{tracksecond}98.60 & \cellcolor{trackbest}\textbf{100.00} & \cellcolor{trackbest}\underline{99.00} & 96.60 & 98.55 & 116.79 \\
        FasterWAM~\cite{zhao2026fasterwam} & Flash-WAM~\cite{akbari2026flashwam} & 98.40 & \cellcolor{trackbest}\textbf{100.00} & \cellcolor{tracksecond}98.80 & 98.00 & \cellcolor{tracksecond}\underline{98.80} & \cellcolor{tracksecond}116.74 \\
        & 1Step-WAM~\cite{su2026onestepwam} & 98.20 & \cellcolor{tracksecond}\underline{99.80} & 98.60 & \cellcolor{trackbest}\textbf{98.60} & \cellcolor{tracksecond}\underline{98.80} & 117.62 \\
        & \textbf{L1FT (Ours)} & \cellcolor{trackbest}99.00 & 99.60 & \cellcolor{tracksecond}98.80 & \cellcolor{tracksecond}\underline{98.20} & \cellcolor{trackbest}\textbf{98.90} & \cellcolor{trackbest}116.70 \\
        \bottomrule
    \end{tabular*}
    \vspace{-.15cm}
\end{table*}

\begin{table}[t]
  \captionsetup{textfont=normalfont}
  \caption{
  \textbf{Real-world dynamic grasping.}
    A Unitree G1 grasps cups from a conveyor belt moving at 3.0\,cm/s.
    We report successful grasps out of 20 trials per policy and cup color.
    Bold and underline mark the best and second-best results per column.
  }
  \label{tab:realworld}
  \vspace{-.20cm}
  \centering
  \footnotesize
  \setlength{\tabcolsep}{3pt}
  \renewcommand{\arraystretch}{1.08}
  \begin{tabular*}{\columnwidth}{@{\extracolsep{\fill}}llccc@{}}
    \toprule
    & & \multicolumn{3}{c}{Color of cup} \\
    \cmidrule(lr){3-5}
    Method & Inference policy & Yellow & Orange & Blue \\
    \midrule
    FastWAM & Original & \underline{15/20} & \underline{12/20} & \underline{8/20} \\
    FastWAM & Native 1 step & 7/20 & 5/20 & 4/20  \\
    \midrule
    FastWAM & \textbf{L1FT (Ours)} & \textbf{16/20} & \textbf{14/20} & \textbf{14/20}  \\
    \bottomrule
  \end{tabular*}
  \vspace{-.150cm}
\end{table}

\noindent\textbf{Real-world benchmark and evaluation protocol.}
We built a conveyor-grasping platform following Long-WAM~\cite{huang2026longwam}, where a Unitree G1 must grasp and lift a moving cup (Fig.~\ref{fig:qc_real}).
The conveyor belt moves at 3.0~cm/s.
We test yellow, orange, and blue cups, with 20 trials per policy and color.
Tab.~\ref{tab:realworld} reports successful grasps for the original multi-step, native one-step, and L1FT fine-tuned one-step variants of FastWAM~\cite{yuan2026fastwam}.
RGB observations come from the head and right wrist cameras, and the task instruction is ``pick up the cup.''
Each variant predicts chunks of $H=32$ absolute actions, each with $d_a=16$ dimensions for 14 arm joints and two grippers.

\noindent\textbf{Real-world training protocol.}
We fine-tune FastWAM's checkpoint trained on this task using $L_1$ supervision of native one-step denoised action chunks.
We retain its video flow matching loss, with both loss weights set to 1.0.
We train only on yellow cups and evaluate the same model on all three colors.
The results on orange and blue cups provide evidence of zero-shot generalization, though we do not make broader claims about generalization capabilities.
}

\ready{
\subsection{Simulated policy performance}
\label{sec:exp_results}
\noindent\textbf{Quantitative comparison.}
As shown in Tabs.~\ref{tab:robotwin} and~\ref{tab:libero}, native one-step inference substantially reduces average SR on RoboTwin~2.0~\cite{chen2025robotwin2}, with smaller decreases on LIBERO~\cite{liu2023libero}.

L1FT matches or exceeds the original ten-step policies' average SRs across all three pretrained WAMs and both benchmarks.
On RoboTwin~2.0, it improves average SR over native one-step inference by 22.2, 57.4, and 24.6 percentage points for FastWAM~\cite{yuan2026fastwam}, ImageWAM~\cite{zhang2026imagewam}, and FasterWAM~\cite{zhao2026fasterwam}, respectively.
It also achieves the highest average SR among the compared step-reduction methods~\cite{su2026onestepwam,luan2026snapflow,akbari2026flashwam,yin2024dmd2} in all six settings.

\noindent\textbf{Qualitative comparison.}
In the ImageWAM and FasterWAM examples in Fig.~\ref{fig:qc_sim}, L1FT succeeds within the step budget, whereas native one-step inference exhausts the budget without success.
}

\subsection{Real-world policy performance}
\label{sec:exp_real_world}

\noindent\textbf{Quantitative comparison.}
Tab.~\ref{tab:realworld} shows that L1FT achieves the highest SR for all three cup colors.
It reaches 80\%, 70\%, and 70\% on yellow, orange, and blue cups, respectively, exceeding the original ten-step policy by 5, 10, and 30 percentage points.
L1FT also reduces per-chunk inference latency from 565.04\,ms to 131.74\,ms, a $4.3\times$ speedup (Fig.~\ref{fig:qc_real}).
At 3.0~cm/s, these latencies correspond to approximately 1.70~cm and 0.40~cm of cup motion during inference.
Shorter delays reduce the mismatch between the observed scene and the scene at action execution.
This helps explain why L1FT outperforms the original ten-step policy.

\noindent\textbf{Qualitative comparison.}
In Fig.~\ref{fig:qc_real}, L1FT secures and lifts the cup from the moving belt, while native one-step inference fails to grasp the cups in the shown trials.
Both policies use one-step action denoising per chunk.

\ready{
\subsection{Ablation studies}
\label{sec:exp_ablation}

Tabs.~\ref{tab:abl_fastwam},~\ref{tab:abl_imagewam}, and~\ref{tab:abl_fasterwam} evaluate two changes to one-step diffusion fine-tuning on RoboTwin~2.0~\cite{chen2025robotwin2}: $L_1$ action supervision and fixed action noise.

\noindent\textbf{One-step diffusion fine-tuning.}
We start with fresh Gaussian action noise and the flow-matching MSE at the pure-noise timestep.
For one-step action denoising, this is equivalent to squared $L_2$ supervision of the predicted action chunk.
On average, these baselines recover about 90\% of the SR lost under native one-step inference, but they still fall short of the original multi-step performance by clear margins.

\noindent\textbf{$L_1$ action supervision.}
With fresh noise in both variants, replacing $L_2$ with $L_1$ consistently improves average SR by 2.10, 2.30, and 2.44 percentage points for FastWAM~\cite{yuan2026fastwam}, ImageWAM~\cite{zhang2026imagewam}, and FasterWAM~\cite{zhao2026fasterwam}, respectively.

\noindent\textbf{Fixed action noise.}
The $L_1$ regression objective trains the model to map current observations and task instructions to demonstrated action chunks.
Resampling noise varies the predictor's input without changing the target, adding randomness not directly related to its regression target.
We therefore fix the Gaussian action noise throughout fine-tuning and inference to simplify the learning of this mapping.
This further improves average SR by 0.46, 0.76, and 0.57 percentage points, respectively.
}

\ready{
\subsection{Inference acceleration}
\label{sec:exp_efficiency}

\noindent\textbf{Native eager inference.}
Tabs.~\ref{tab:robotwin} and~\ref{tab:libero} show that L1FT achieves $3.1\times$ to $4.3\times$ native eager E2E speedups over the original multi-step policies across all pretrained WAMs and both benchmarks.
L1FT runs at nearly the same latency as native one-step inference.

\begin{table}[t]
    \centering
    \captionsetup{textfont=normalfont}
    \caption{
    \ready{
        \textbf{FastWAM~\cite{yuan2026fastwam} ablations on RoboTwin~2.0~\cite{chen2025robotwin2}.}
        FM denotes flow matching, and the one-step flow-matching MSE loss is equivalent to an $L_2$ regression loss on the native one-step denoised actions.
        $L_1$ improves SR over this baseline, and fixed noise yields a small additional gain.
        ``Original'' uses ten action denoising steps, and the other rows use one.
        SR evaluation and the native eager P50 timing protocols follow Tab.~\ref{tab:robotwin}.
        Bold and underline mark the best and second-best SR.
    }
    }
    \label{tab:abl_fastwam}
    \vspace{-.2cm}
    \footnotesize
    \setlength{\tabcolsep}{2.5pt}
    \renewcommand{\arraystretch}{1.12}
    \begin{tabular*}{\columnwidth}{@{\extracolsep{\fill}}lcccc@{}}
        \toprule
        & \multicolumn{3}{c}{Success rate (\%) $\uparrow$} & P50 latency \\
        \cmidrule(lr){2-4}
        Policy / ablation & Clean & Random & Average & (ms) $\downarrow$ \\
        \midrule
        Native one-step & 70.12 & 68.08 & 69.10 & 131.27 \\
        Fresh noise + $L_2$ / FM MSE & 89.92 & 87.56 & 88.74 & 131.27 \\
        Fresh noise + $L_1$ & \underline{91.88} & 89.80 & 90.84 & 131.27 \\
        Original & 91.76 & \textbf{90.64} & \underline{91.20} & 562.31 \\
        Fixed noise + $L_1$ (L1FT) & \textbf{92.24} & \underline{90.36} & \textbf{91.30} & 131.35 \\
        \bottomrule
    \end{tabular*}
    \vspace{-.15cm}
\end{table}

\begin{table}[t]
    \centering
    \captionsetup{textfont=normalfont}
    \caption{
    \ready{
        \textbf{ImageWAM~\cite{zhang2026imagewam} ablations on RoboTwin~2.0~\cite{chen2025robotwin2}.}
        Notation and timing follow Tab.~\ref{tab:abl_fastwam}.
    }
    }
    \label{tab:abl_imagewam}
    \vspace{-.2cm}
    \footnotesize
    \setlength{\tabcolsep}{2.5pt}
    \renewcommand{\arraystretch}{1.12}
    \begin{tabular*}{\columnwidth}{@{\extracolsep{\fill}}lcccc@{}}
        \toprule
        & \multicolumn{3}{c}{Success rate (\%) $\uparrow$} & P50 latency \\
        \cmidrule(lr){2-4}
        Policy / ablation & Clean & Random & Average & (ms) $\downarrow$ \\
        \midrule
        Native one-step & 35.64 & 36.68 & 36.16 & 94.53 \\
        Fresh noise + $L_2$ / FM MSE & 90.76 & 90.20 & 90.48 & 94.53 \\
        Fresh noise + $L_1$ & 93.56 & 92.00 & 92.78 & 94.53 \\
        Original & \underline{93.62} & \underline{93.28} & \underline{93.45} & 314.73 \\
        Fixed noise + $L_1$ (L1FT) & \textbf{93.64} & \textbf{93.44} & \textbf{93.54} & 94.36 \\
        \bottomrule
    \end{tabular*}
\end{table}

\begin{table}[t]
    \centering
    \captionsetup{textfont=normalfont}
    \caption{
    \ready{
        \textbf{FasterWAM~\cite{zhao2026fasterwam} ablations on RoboTwin~2.0~\cite{chen2025robotwin2}.}
        Notation and timing follow Tab.~\ref{tab:abl_fastwam}.
    }
    }
    \label{tab:abl_fasterwam}
    \vspace{-.2cm}
    \footnotesize
    \setlength{\tabcolsep}{2.5pt}
    \renewcommand{\arraystretch}{1.12}
    \begin{tabular*}{\columnwidth}{@{\extracolsep{\fill}}lcccc@{}}
        \toprule
        & \multicolumn{3}{c}{Success rate (\%) $\uparrow$} & P50 latency \\
        \cmidrule(lr){2-4}
        Policy / ablation & Clean & Random & Average & (ms) $\downarrow$ \\
        \midrule
        Native one-step & 67.44 & 68.42 & 67.93 & 116.52 \\
        Fresh noise + $L_2$ / FM MSE & 89.74 & 89.24 & 89.49 & 116.52 \\
        Fresh noise + $L_1$ & 91.98 & 91.88 & 91.93 & 116.52 \\
        Original & \textbf{92.86} & \underline{91.90} & \underline{92.38} & 421.60 \\
        Fixed noise + $L_1$ (L1FT) & \underline{92.64} & \textbf{92.36} & \textbf{92.50} & 116.52 \\
        \bottomrule
    \end{tabular*}
\end{table}

\begin{table}[t]
    \centering
    \captionsetup{textfont=normalfont}
    \caption{
    \ready{
        \textbf{Hardware acceleration of L1FT on RoboTwin~2.0~\cite{chen2025robotwin2}.}
        P50 latency is measured in ms on one H100 at batch size~1.
        We apply CUDA Graphs and selective compilation, then task-condition precomputation.
        End-to-end means from CPU observations to CPU actions.
        FW, IW, and FrW denote FastWAM~\cite{yuan2026fastwam}, ImageWAM~\cite{zhang2026imagewam}, and FasterWAM~\cite{zhao2026fasterwam}, respectively.
        Bold and underline mark the lowest and second-lowest latency per column.
    }
    }
    \label{tab:robotwin_latency}
    \vspace{-.2cm}
    \footnotesize
    \setlength{\tabcolsep}{3pt}
    \renewcommand{\arraystretch}{1.12}
    \begin{tabular*}{\columnwidth}{@{\extracolsep{\fill}}lcccc@{}}
        \toprule
        & \multicolumn{3}{c}{End-to-end} &  \\
        \cmidrule(lr){2-4} \cmidrule(l){5-5}
        Method & Eager & 
        + Graphs \& Compil.
        & + Precomp. & No I/O \\
        \midrule
        L1FT (FW) & 131.35 & \textbf{34.53} & \textbf{25.82} & \underline{23.09} \\
        L1FT (IW) & \textbf{94.36} & 70.10 & \underline{26.84} & \textbf{20.18} \\
        L1FT (FrW) & \underline{116.52} & \underline{37.15} & 28.38 & 25.72 \\
        \bottomrule
    \end{tabular*}
    \vspace{-.15cm}
\end{table}

\begin{table}[t]
    \centering
    \captionsetup{textfont=normalfont}
    \caption{
    \ready{
        \textbf{Hardware acceleration of L1FT on LIBERO~\cite{liu2023libero}.}
        Hardware optimizations, timing, and notation follow Tab.~\ref{tab:robotwin_latency}.
    }
    }
    \label{tab:libero_latency}
    \vspace{-.2cm}
    \footnotesize
    \setlength{\tabcolsep}{3pt}
    \renewcommand{\arraystretch}{1.12}
    \begin{tabular*}{\columnwidth}{@{\extracolsep{\fill}}lcccc@{}}
        \toprule
        & \multicolumn{3}{c}{End-to-end} &  \\
        \cmidrule(lr){2-4} \cmidrule(l){5-5}
        Method & Eager & 
        + Graphs \& Compil.
        & + Precomp. & No I/O \\
        \midrule
        L1FT (FW) & 133.36 & \textbf{34.80} & \textbf{26.14} & \textbf{22.33} \\
        L1FT (IW) & \textbf{99.04} & 85.29 & 31.18 & \underline{23.62} \\
        L1FT (FrW) & \underline{116.70} & \underline{35.90} & \underline{27.14} & 23.69 \\
        \bottomrule
    \end{tabular*}
    \vspace{-.15cm}
\end{table}

\noindent\textbf{Hardware acceleration.}
Tabs.~\ref{tab:robotwin_latency} and~\ref{tab:libero_latency} report cumulative gains from CUDA Graphs and selective compilation, followed by task-condition precomputation.
Together, these optimizations provide a further $3.2\times$ to $5.1\times$ E2E speedup over native eager inference, with P50 latencies of 25.82 to 31.18\,ms.
Given the same inputs, the accelerated model produces full action chunks that are bitwise identical to those produced before acceleration.
Note that ImageWAM~\cite{zhang2026imagewam} gains most from precomputation because its Qwen text encoder~\cite{yang2025qwen3}, which provides the task conditions, accounts for about 45\% of the native eager E2E latency (44.78\,ms of 99.04 on LIBERO~\cite{liu2023libero} and 41.83\,ms of 94.36 on RoboTwin~2.0~\cite{chen2025robotwin2}).
With all optimizations applied, we also measure GPU computation time, excluding CPU I/O processing.
This finally yields a $15.6\times$ to $24.4\times$ speedup on RoboTwin~2.0 over the original multi-step policies' E2E latencies.
}
\section{Conclusion}
\label{sec:conclusion}

As WAMs spend less time on future imagination at inference, iterative action denoising becomes a major source of latency.
Simply reducing action denoising to one step can substantially degrade task success.
We introduce L1FT, a simple fine-tuning recipe for adapting pretrained WAMs to one-pass action prediction through direct $L_1$ supervision of demonstrated action chunks.
We evaluate L1FT on FastWAM~\cite{yuan2026fastwam}, ImageWAM~\cite{zhang2026imagewam}, and FasterWAM~\cite{zhao2026fasterwam}, where iterative action denoising dominates inference time.
On LIBERO~\cite{liu2023libero} and RoboTwin~2.0~\cite{chen2025robotwin2}, L1FT matches or exceeds the original multi-step policies' average success rates with substantially reduced inference latency.
Hardware acceleration reduces latency further.
Real-world dynamic grasping with FastWAM also supports L1FT's effectiveness.

\noindent\textbf{Limitation and future work.}~Our work focuses on accelerating short-horizon next-action-chunk prediction on trained tasks.
Future work could combine high-level agentic systems for planning and reasoning with a WAM fine-tuned using L1FT for low-latency action prediction, supporting long-horizon and unfamiliar tasks.

\section{LLM Usage Statement}

We use GPT-6 Astra~\cite{openai2026gpt6astra} to edit or refine author-produced content in paper writing, implementation, and experiments.
We take full responsibility for all submitted content.

\FloatBarrier
{
    \small
    \bibliographystyle{ieeenat_fullname}
    \bibliography{main}
}


\end{document}